\documentclass[11pt]{article}
\usepackage[margin=1in]{geometry}
\usepackage[T1]{fontenc}
\usepackage{lmodern}
\usepackage{amsmath,amssymb}
\usepackage{graphicx}
\usepackage{booktabs}
\usepackage{multirow}
\usepackage{authblk}
\usepackage{cite}
\usepackage{url}
\usepackage{xurl}
\usepackage[font=small,labelfont=bf]{caption}
\usepackage[hidelinks]{hyperref}
\graphicspath{{figs/}}
\title{Exact-Geometry Retrieval of Mechanical Parts from B-rep CAD Files}
\author[1]{Vidit Bhatnagar}
\author[1]{Jayanta Basak}
\author[2]{Debashis Guha}
\affil[1]{FutureCraft\\ \texttt{vidit.bhatnagar@futurecraft.tech}, \texttt{jayanta.basak@futurecraft.tech}}
\affil[2]{SP Jain School of Global Management\\ \texttt{debashis.guha@spjain.org}}
\date{December 2026}

\begin{document}
\maketitle

\begin{abstract}
A mechanical part is identified by its exact geometry, yet the same part saved twice rarely gives the same file: its faces are split differently, it is turned, or it is exported by another geometry kernel. We describe how PartGround finds parts in a CAD library from an exact boundary representation (B-rep). A part is split into \emph{pieces}, touching faces that lie on one exact surface, and each piece is described by 22 hand-designed numbers measured in the part's own axes; a part gets 29. Rotated copies, and copies whose faces were split and then rotated, are found first in 100\% of cases among 99,957 Zero-to-CAD parts and 38,777 real Fusion~360 designs, and 571 of 572 among 21,730 real ABC parts; three further kinds of re-cut are found first in 100\% of cases among 423 parts. A whole-part search takes 0.14\,ms among 19,995 parts, and a part needs about 12\,KB of storage. Point-cloud and B-rep encoders trained on rotations and cuts lose first place on 11 to 23\% of rotated copies, and the pretrained OpenShape finds 27\% first. On similar parts the pieces give a gain over simpler descriptors: 98.6\% of the top five come from the query's family, against 83.2\% for an area-share descriptor. Half a part cut through its faces is the hard case, and there pieces are one useful signal rather than a solution: alone they put the right part in the top five for 25\% of queries among 5,000 parts, but after a rough size of the whole part narrows the library (simulated as the true size with up to 10\% error per side), 84\% among 5,000 parts, 46\% among 99,957 and 93\% among 21,730 real ABC parts, whose sizes narrow the library further. Every number is traceable to a stored run, with paired tests for the main comparisons.
\end{abstract}


\section{Introduction}
Manufacturers keep thousands of CAD parts, and finding one again usually depends on a file name or a part number. When those fail, parts are redrawn and bought twice. The duplicates are easy to find in public data: of the parts we fingerprinted from four chunks of the ABC dataset~\cite{koch2019abc}, 19.4\% (5,238) were exact duplicates of another part.

A search engine for parts has to recognise three situations. The same part may be saved differently: its faces split by another modelling history, its seams moved, the part rotated, or the file written by another kernel. The file changes, the part does not, and the right answer is that part, first. A similar part, of the same family or a near variant, should rank above unrelated parts. And a user may hold only part of a part, for example half of it cut through its faces, from which the whole must be found.

Two routes are open. One learns a representation from data, as B-rep networks such as UV-Net~\cite{jayaraman2021uvnet} and BRepNet~\cite{lambourne2021brepnet} do; invariance to rotation then has to be learned too, and networks that score over 95\% on aligned benchmarks can fall to about 10\% under arbitrary rotations~\cite{ballegeer2026fovnet}. The other measures exact geometry directly. We take the second route: the representation is invariant by construction, needs no training and can be explained to an engineer number by number. This paper states what that buys and what it does not.

\textbf{Claim.} When a part's exact B-rep is available, exact surfaces in the part's own axes find the same part when its faces are re-cut or it is rotated (such copies are found first in 100\% of cases at scale on generated and Fusion~360 parts, and in 571 of 572 on real ABC parts), they rank similar parts better than simpler descriptors (98.6\% against 83.2\%), and for partial parts they are one useful signal that CAD facts such as size make effective.

\textbf{Contributions.}
\begin{itemize}
\item A hand-designed exact B-rep representation: \emph{pieces} (touching faces on one exact surface, 22 numbers each) and a part fingerprint (29 numbers), with formal definitions, a whole-part search and a pieces vote for fragments (Section~\ref{sec:method}).
\item Evidence that rotated and split-and-rotated copies are found first in 100\% of cases at scale on generated parts and real Fusion~360 designs, and in 571 of 572 cases on real ABC parts, where sampled, pretrained and trained descriptors lose first place; three further kinds of re-cut were tested on 423 parts (Sections~\ref{sec:copies} and~\ref{sec:learned}).
\item A gain over simpler descriptors on similar parts and near variants (Section~\ref{sec:similar}).
\item A measured account of half parts cut through their faces: pieces alone are weak, a size fact applied first makes them useful, and the gain shrinks as the library grows, on three datasets (Section~\ref{sec:halves}).
\item The costs and limits: speed, storage, file exchange, mirror images and fragments smaller than half a part (Sections~\ref{sec:exchange} to~\ref{sec:speed}).
\end{itemize}

\textbf{Companion papers.} This paper is one of three companion papers. A companion paper studies how to find a part from pictures when no exact geometry exists~\cite{pg2}; a third describes the retrieval layer that combines both with a language interface, as a basis for retrieval-augmented generation over CAD libraries, and reports the results of fusing pieces with pictures~\cite{pg3}. Each reports its own experiments; the shared system is summarised here only as far as this paper needs it.

\section{Related Work}
\textbf{Learning on B-reps.} Large CAD datasets, ABC~\cite{koch2019abc}, DeepCAD~\cite{wu2021deepcad}, the Fusion~360 Gallery~\cite{willis2021fusion} and Zero-to-CAD~\cite{ataei2026zerotocad}, made learning on CAD possible. UV-Net~\cite{jayaraman2021uvnet} samples each face as a grid in its parameter domain and passes messages over the face adjacency graph; BRepNet~\cite{lambourne2021brepnet} convolves over oriented coedges; GC-CAD retrieves mechanical parts with a self-supervised graph network~\cite{quan2024gccad}; BRepCLIP aligns B-rep geometry with text and image embeddings~\cite{usama2026brepclip}, and SpectraBRep retrieves B-rep models from text~\cite{yi2026spectra}. FoV-Net~\cite{ballegeer2026fovnet} addresses the rotation sensitivity of these networks: it describes each face in a local reference frame, casts field-of-view rays to record its neighbours, and learns per-face features with small CNNs and a graph attention network, reporting state-of-the-art classification and segmentation under arbitrary rotations. FoV-Net obtains invariance by designing invariant inputs and still learns its features from labelled data for a given task. Our pieces are invariant in the stored numbers themselves and need no training; the price is that the numbers are fixed by hand. We did not run FoV-Net, whose tasks are classification and segmentation; we compare with a UV-Net-style encoder and a point-cloud encoder trained for exactly our task, with rotation and cut augmentation (Section~\ref{sec:learned}).

\textbf{Shape descriptors and 3D retrieval.} Engineering shape search is an old field~\cite{iyer2005shape,cardone2003survey,jayanti2006esb,funkhouser2003search}. Global descriptors summarise a shape in one vector: the D2 shape distribution, a histogram of distances between random surface points~\cite{osada2002d2}, and the Light Field Descriptor, which compares silhouettes from many views~\cite{chen2003lfd}; multi-view networks describe a shape by rendered views~\cite{su2015mvcnn}. Point-cloud networks such as DGCNN~\cite{wang2019dgcnn} learn from sampled points, and 3D foundation models such as OpenShape~\cite{liu2023openshape} align point encoders with image and text embeddings. All of these see a tessellation or a sample of the surface, so re-cutting a face or rotating the part changes their input; the exact surfaces of a B-rep do not change.

\textbf{Engineering practice.} PLM vendors sell geometric search without published accuracy~\cite{autodesk2026findsimilar,siemens2017geolus}. STEP-Parts~\cite{fan2026stepparts} merges adjacent faces of the same analytic type that meet within $8^\circ$ of tangency, to produce instance labels for learning; our pieces group only faces on one exact surface, and they are searched rather than labelled.

\section{Method}\label{sec:method}
\begin{figure}[t]
\centering
\includegraphics[width=\textwidth]{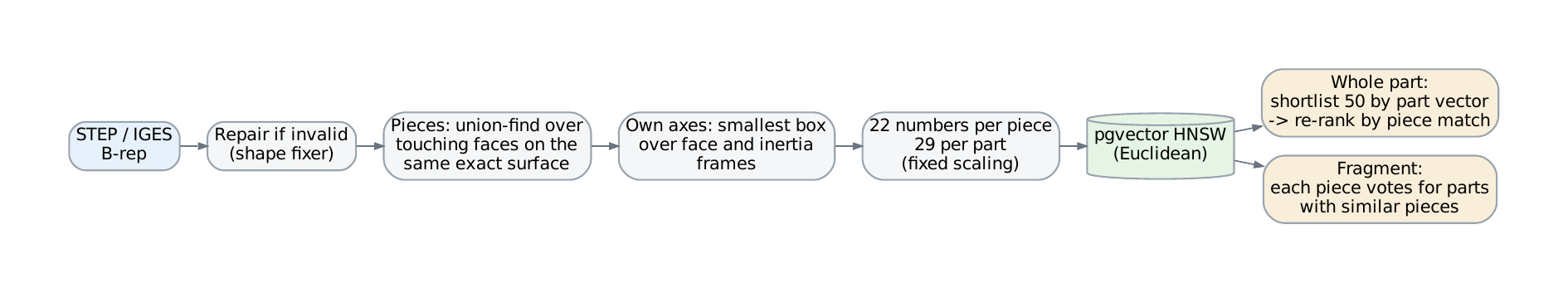}
\caption{The geometry engine. No geometry is rebuilt, so re-cut faces cannot change a piece; whole parts are shortlisted by their fingerprint and re-ranked by piece match, and fragments vote through their pieces.}
\label{fig:engine}
\end{figure}

Fig.~\ref{fig:engine} shows the engine. It reads a STEP or IGES solid, repairs it if needed, groups its faces into pieces, finds the part's own axes, and stores one vector per piece and one per part. Nothing is learned, and no geometry is rebuilt.

\subsection{Pieces}
A file that fails OpenCASCADE's validity check is repaired with its shape fixer. Faces that touch and lie on the same analytic surface (equal type and parameters within $10^{-6}$ of the part diagonal), or freeform faces whose outward normals agree within $2^\circ$ at three points of the shared edge, are merged by union-find into a \emph{piece} $p$. A face split into nine by another modelling history, or a cylinder cut along a different seam, therefore still yields one piece. Each piece has an area $A_p$, an area-weighted centre, a surface type $\tau_p$ (plane, cylinder, cone, sphere, torus, freeform or other), a characteristic direction $\mathbf{d}_p$ (plane normal or axis of revolution; none for spheres and freeform), a characteristic radius $r_p$ (cylinder radius, cone radius at the piece centre, sphere radius, torus minor radius; 0 otherwise) and a sign $\sigma_p\in\{+1,-1,0\}$: $+1$ when the outward normal points towards the axis or centre (a hole or concave round), $-1$ for a boss, 0 for planes and freeform. Logarithms written $\log$ are base 10; the one written $\ln$, in Eq.~(\ref{eq:nb}), is natural. Lengths, areas and volumes are in the file's model units.

\subsection{The part's own axes}
The part's axes $\mathbf{a}_1,\mathbf{a}_2,\mathbf{a}_3$ and sorted sizes $L\ge W\ge H$ are those of the smallest box over candidate frames built from pairs of perpendicular main face directions, a face direction with the in-plane inertia axis, and the inertia axes. A rotated copy gets the same frame. Because axes come from exact geometry, cutting faces does not move them; an earlier version that measured them on a mesh did move them (an 84$\times$80$\times$15\,mm part became 113$\times$65$\times$15\,mm once its faces were cut).

\subsection{Piece and part vectors}
With $\kappa_1=\mathrm{clip}\big(((L-W)/L-0.03)/0.04,0,1\big)$ and $\kappa_3=\mathrm{clip}\big(((W-H)/W-0.03)/0.04,0,1\big)$, which measure how clear the long and short axes are, the twelve own numbers of a piece are
\begin{equation}
\mathbf{b}_p=\Big[\,\mathbf{1}[\tau_p],\;\tfrac{1}{2}\log(A_p+1),\;\tfrac{1}{1.5}\log(r_p+1),\;0.7\,\sigma_p,\;\tfrac{1}{2}\big(\kappa_1|\mathbf{d}_p\!\cdot\!\mathbf{a}_1|+\tfrac{1-\kappa_1}{2}\big),\;\tfrac{1}{2}\big(\kappa_3|\mathbf{d}_p\!\cdot\!\mathbf{a}_3|+\tfrac{1-\kappa_3}{2}\big)\Big],
\end{equation}
where $\mathbf{1}[\tau_p]$ is the 7-slot one-hot type, the radius term is 0 when $r_p=0$, and both direction terms are 0.25 when $\mathbf{d}_p$ is undefined. When two sides are within 3\% of each other the axis is unclear and the direction term tends to 0.25; above 7\% it is clear; in between it blends smoothly, so no part sits on a switch. With $\mathcal{N}(p)$ the pieces sharing an edge with $p$ (restricted, in a partial query, to the pieces present), ten neighbour numbers follow:
\begin{equation}
\mathbf{n}_p=\Big[\,\tfrac{1}{2}\ln(1+|\mathcal{N}(p)|),\;0.7\,\overline{\mathbf{1}[\tau_j]},\;0.5\,\overline{\mathbf{1}[\sigma_j>0]},\;\tfrac{1}{2}\big(\overline{\log A_j}-\log A_p\big)\Big],\qquad \overline{x_j}=\frac{1}{|\mathcal{N}(p)|}\sum_{j\in\mathcal{N}(p)}x_j,
\label{eq:nb}
\end{equation}
all zeros when $p$ has no neighbour; $\ln$ is the natural logarithm, as in the code. The piece vector is $\mathbf{v}_p=[\mathbf{b}_p,\mathbf{n}_p]$, 22 numbers. With area shares $w_p=A_p/\sum A$, total area $A$, volume $V$ and $n$ pieces, the part vector is
\begin{equation}
\mathbf{u}=\Big[\sum_p w_p\mathbf{v}_p,\;\tfrac{1}{2}\log L,\;\tfrac{1}{2}\log W,\;\tfrac{1}{2}\log H,\;\tfrac{1}{2}\log A,\;\tfrac{1}{3}\log V,\;5\,\tfrac{V^{2/3}}{A},\;\tfrac{1}{2}\log(n+1)\Big]\in\mathbb{R}^{29}.
\end{equation}
All scalings are fixed constants, so adding parts never changes a stored vector.

\subsection{Search}
With the kernel $K(\mathbf{x},\mathbf{y})=\exp(-\|\mathbf{x}-\mathbf{y}\|^2/2)$, a query with pieces $\mathbf{q}_i$ and area shares $w_i$, and a library part $P$ with pieces $\mathbf{c}_j$ and shares $w'_j$,
\begin{equation}
\mathrm{cov}(Q\to P)=\sum_i w_i\max_j K(\mathbf{q}_i,\mathbf{c}_j),\qquad \mathrm{match}(Q,P)=\tfrac{1}{2}\big(\mathrm{cov}(Q\to P)+\mathrm{cov}(P\to Q)\big).
\end{equation}
A \emph{whole part} is shortlisted by its 50 nearest part vectors (Euclidean distance) and the shortlist is ordered by match (two-step search; the one-step search stops at the shortlist order). A \emph{fragment} is ranked by the pieces vote
\begin{equation}
\mathrm{vote}(Q,P)=\sum_i w_i\max_{\,j\in\mathcal{K}_{40}(\mathbf{q}_i)\cap P}K(\mathbf{q}_i,\mathbf{c}_j),
\end{equation}
where $\mathcal{K}_{40}(\mathbf{q}_i)$ are the 40 library pieces nearest to $\mathbf{q}_i$ (the maximum is 0 when none belongs to $P$); a re-rank reorders the top 50 by votes by $\mathrm{cov}(Q\to P)$. This follows GLOM's idea that a whole is recognised through its parts~\cite{hinton2021glom}. Part and piece vectors are searched through HNSW graphs~\cite{malkov2016hnsw}.

\subsection{CAD facts first}
Some facts about a part are known exactly in the library and roughly by the user, above all its size. A user-given size $\hat{\mathbf{s}}$ (three sorted sides) keeps part $P$ with sorted sides $\mathbf{D}(P)$ only if $\max_k |D_k(P)/\hat{s}_k-1|\le t$, with $t=0.15$; the vote and re-rank then order what passes. In the experiments the size is simulated: each side carries an error of up to 10\%, so the 15\% tolerance keeps the true part.

\subsection{A hand-designed descriptor: where the numbers come from}
The numbers 22 and 29 are counts of slots, not tuned values. A piece has twelve numbers of its own (seven one-hot slots for the surface type, one each for log area, log radius and the hole-or-boss sign, and two for its direction relative to the longest and shortest axes) and ten numbers about its neighbours (one count, seven for their mean surface type, one for their share of holes and one for their size relative to the piece): $12+10=22$. A part takes the area-weighted mean of its piece vectors and adds seven global numbers (log length, width, height, area and volume, compactness and log piece count): $22+7=29$. The constants inside them (the log scalings, the 0.7 and 0.5 weights, the 3--7\% blend, the kernel width, 40 nearest pieces and a shortlist of 50) were chosen by hand so that the terms span similar ranges, not fitted to any query set; Section~\ref{sec:settings} reports how far results move when the search settings change, while the descriptor's own constants were not varied.

The descriptor borrows openly. Surface-type and size statistics come from the feature-based shape descriptors of classical engineering shape search~\cite{cardone2003survey,iyer2005shape}; measuring in the part's own axes and sorting its box sides is the pose normalisation long used in 3D retrieval; weighting by area follows histogram descriptors such as shape distributions~\cite{osada2002d2}; the idea of recognising a whole through its parts is GLOM's~\cite{hinton2021glom}; and grouping faces of one surface is close to the merging in STEP-Parts~\cite{fan2026stepparts}, made exact. What is new is the combination: exact surfaces as the unit, every number defined in the part's own frame, and a vote that lets a fragment reach the part through any of its pieces.

Two properties follow by construction and are measured below. A rotated copy has the same pieces and the same axes, so the same vectors. A re-cut copy has the same surfaces, so the same pieces. Two properties are deliberately absent: every entry uses absolute values of direction cosines, so a part and its mirror image receive identical vectors (Section~\ref{sec:mirror}), and no entry encodes where a piece lies on the part.

\section{Experimental Setup}\label{sec:setup}
\textbf{Data.} Table~\ref{tab:data} lists the libraries. Zero-to-CAD~\cite{ataei2026zerotocad} parts are generated by a program, with exact STEP solids and no real units; ABC~\cite{koch2019abc} parts are real STEP files exported by Onshape, whose Parasolid kernel is independent of the OpenCASCADE kernel we use; the Fusion~360 Gallery segmentation set~\cite{lambourne2021brepnet,willis2021fusion} holds bodies designed by people in Autodesk Fusion~360, each scaled to a longest side of 20 units, so a size fact there carries proportions only. Files with several solids, outside the face-count range or too large were skipped (32.3\% of the four ABC chunks, 8.3\% of the Fusion~360 files), and exact duplicates were removed before any test.

\begin{table}[t]
\caption{Libraries. Queries are the first 300 parts of each scale library unless stated.}
\label{tab:data}
\centering\small
\begin{tabular}{lrp{9.3cm}}
\toprule
Library & Parts & Content\\
\midrule
Zero-to-CAD test shard & 423 & 430 generated parts from one test shard; 7 left out of both library and queries because cutting changed their area or volume\\
Generated families & 320 & 8 families (plate with holes, L-bracket, flange, stepped shaft, bushing, U-channel, block with pocket, hex standoff); 24 near-variant sets\\
Zero-to-CAD, scale & 19,995 & 20,000 test parts fingerprinted; nested libraries of 430 to 19,995, each holding the 300 query parts (the 430-part library is not the test shard above)\\
Zero-to-CAD-100k & 99,957 & the whole release, fingerprinted on CPU\\
ABC, one chunk & 5,846 & 942 exact duplicates (13.9\%) removed\\
ABC, four chunks & 21,730 & 40,000 files; 5,238 exact duplicates (19.4\%) removed; 54.9 pieces per part\\
Fusion 360 Gallery & 38,777 & 42,912 bodies; 557 exact duplicates (1.4\%) removed; 23.1 pieces per part\\
\bottomrule
\end{tabular}
\end{table}

\textbf{Queries.} \emph{Altered copies}: faces split 2$\times$2 and 3$\times$3, seams split, a random rotation of 20--70$^\circ$, and a 3$\times$3 split plus rotation, all written with OpenCASCADE and repaired before searching. \emph{Similar parts}: each generated part against its family, and each near-variant set (+5\%, +15\%, +30\%) in order. \emph{Half parts cut through their faces}: each query part is intersected with a half-space through its area median (an OpenCASCADE Boolean common); faces are cut, a flat cut face appears, and the half is fingerprinted in its own axes (293 of 300 Zero-to-CAD parts cut, 295 ABC parts, 300 Fusion~360 parts). An earlier protocol kept whole pieces of the half, which are exact copies of the library part's own pieces, so it leaked the answer; it is not reported. \emph{Smaller fragments}: a quarter and a tenth of the part, and box-shaped fragments around a surface point or around the largest hole. \emph{File exchange}: an IGES round trip, every face converted to a B-spline and written as IGES, and the same followed by recognition of analytic surfaces on entry.

\textbf{Baselines.} A face-count descriptor and an area-share descriptor (11 numbers each, standardised, Euclidean); D2~\cite{osada2002d2}; the Light Field Descriptor~\cite{chen2003lfd} with one light field per model; OpenShape's public PointBERT encoder~\cite{liu2023openshape} on 10,000 surface points; a DGCNN~\cite{wang2019dgcnn} on 1,024 points and a UV-Net-style B-rep encoder~\cite{jayaraman2021uvnet} (faces sampled as 10$\times$10 grids of points, normals and trimming mask, a small CNN per face and three graph-isomorphism layers), both trained with SimCLR~\cite{chen2020simclr} for two hours on one T4 GPU on 20,000 Zero-to-CAD training parts that share no part with the library, with random rotations and random planar cuts as augmentations. Picture encoders are the subject of the companion paper~\cite{pg2}.

\textbf{Measures.} Hit@$k$ is the share of queries whose true part ranks at most $k$; ties count against the method. Larger libraries are nested and add only distractors, with the same queries. Paired methods are compared by the exact McNemar test on discordant queries (reported as ``$a$ queries against $b$''), and intervals are Wilson 95\% intervals. Runs are scripted notebooks on hosted services (one T4 GPU, or four CPU cores where no GPU is needed); each records its code, inputs and seeds (Appendix~\ref{app:runs}).

\section{Results}\label{sec:results}
\subsection{The same part saved differently}\label{sec:copies}
Table~\ref{tab:copies} shows the 423 Zero-to-CAD parts. Once files are repaired, every altered copy is found first by both the pieces and the area-share baseline; counting faces fails as soon as a face is split. Invariance alone therefore does not distinguish pieces from a simple descriptor on clean, repaired files; it does distinguish both from descriptors that sample the surface.

\begin{table}[t]
\caption{Altered copies found first, 423 Zero-to-CAD parts.}
\label{tab:copies}
\centering\small
\begin{tabular}{lccc}
\toprule
Change & Face-count & Area-share & Pieces (one- and two-step)\\
\midrule
Faces split 2$\times$2 & 26.0\% & 100\% & 100\%\\
Faces split 3$\times$3 & 8.7\% & 100\% & 100\%\\
Seam split & 84.2\% & 100\% & 100\%\\
Rotation & 24.3\% & 100\% & 100\%\\
Split 3$\times$3 + rotation & 5.7\% & 100\% & 100\%\\
\bottomrule
\end{tabular}
\end{table}

Table~\ref{tab:scale} follows the copies as the library grows and onto real parts. Pieces find every rotated and every split-and-rotated copy first among 99,957 Zero-to-CAD parts (95\% interval 98.7--100\%) and 38,777 Fusion~360 designs, and all 298 rotated copies and 273 of 274 split copies among 21,730 ABC parts; the one miss ranks second. D2, which samples a triangulation that re-cutting disturbs, falls to 30.5\% of split copies at 99,957 parts. On real ABC parts the area-share baseline is no longer perfect (98.6 to 98.9\% among 5,846, depending on the change).

\begin{table}[t]
\caption{Copies found first as libraries grow and on real parts (pieces / D2).}
\label{tab:scale}
\centering\small
\begin{tabular}{lrcc}
\toprule
Library & Parts & Rotated copy & Split 3$\times$3 + rotated\\
\midrule
Zero-to-CAD & 19,995 & 100\% / 96.7\% & 100\% / 44.7\%\\
Zero-to-CAD & 99,957 & 100\% / 93.7\% & 100\% / 30.5\%\\
ABC, four chunks & 21,730 & 100\% / 95.3\% & 99.6\% / 71.5\%\\
Fusion 360 Gallery & 38,777 & 100\% / 95.0\% & 100\% / 53.3\%\\
\bottomrule
\end{tabular}
\end{table}

\subsection{Learned and pretrained descriptors}\label{sec:learned}
\begin{figure}[t]
\centering
\includegraphics[width=\textwidth]{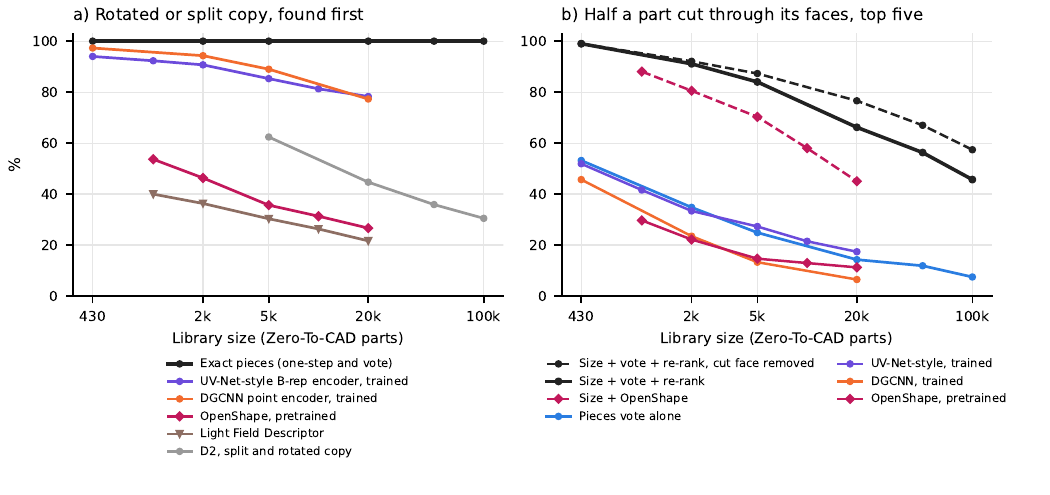}
\caption{(a) Rotated copies (for D2, split-and-rotated copies) found first: exact pieces find both kinds at 100\% up to 99,957 parts; trained, pretrained and sampled descriptors do not. (b) Half a part cut through its faces, right part in the top five, 293 queries: geometry alone is weak and falls with library size; a size fact first keeps the pieces useful. Pictures are not used here.}
\label{fig:exact}
\end{figure}

Fig.~\ref{fig:exact}a compares the pieces with descriptors that see sampled surfaces. The DGCNN trained on rotations and cuts finds 89.0\% of rotated copies first at 5,000 parts and 77.3\% at 19,995, so it loses first place on 11\% and 23\% of them; the UV-Net-style B-rep encoder loses 15\% and 22\% (65 queries against 0 at 19,995, $p<10^{-19}$). Both keep most copies in the top five (94.7\% and 89.7\% at 19,995). The pretrained OpenShape finds 26.7\% of rotated copies first at 19,995 parts, because its embedding changes with orientation, and the Light Field Descriptor 21.7\%; on Fusion~360 designs they find 33.7\% and 30.0\% among 38,777. Invariance learned from data is weaker than invariance that holds by construction. A larger encoder or a longer training run may do better: these runs fix the budget at two GPU hours.

\subsection{Similar parts and near variants}\label{sec:similar}
On similar parts, the pieces outperform the simpler descriptors (Table~\ref{tab:similar}). Among the 320 generated parts, 98.6\% of the top five come from the query's own family with the two-step search, against 83.2\% for area-share and 91.2\% for face counts. Near variants, the same part at +5\%, +15\% and +30\%, are ordered correctly in all 24 sets by both the pieces and area-share, against 37.5\% by face counts. Area-share keeps the right areas but not their directions or neighbours, which is what separates one family from another.

\begin{table}[t]
\caption{Similar parts (320 generated parts in 8 families).}
\label{tab:similar}
\centering\small
\begin{tabular}{lcccc}
\toprule
Test & Face-count & Area-share & Pieces, one-step & Pieces, two-step\\
\midrule
Top five from the same family & 91.2\% & 83.2\% & 97.6\% & \textbf{98.6\%}\\
Near variants in the right order (24 sets) & 37.5\% & 100\% & 100\% & 100\%\\
\bottomrule
\end{tabular}
\end{table}

\subsection{Half a part cut through its faces}\label{sec:halves}
Table~\ref{tab:halves} and Fig.~\ref{fig:exact}b show the hard case. \emph{Single signals are weak.} At 5,000 parts the pieces vote puts 24.9\% of halves in the top five; a re-rank adds 10 points. The UV-Net-style encoder trained on exactly this cut ties the vote at every size (17.4\% against 14.3\% at 19,995; 32 queries against 23, $p=0.28$), the trained DGCNN is weaker (13.3\% at 5,000), and OpenShape ties the vote (11.3\% against 14.3\% at 19,995; 24 against 33, $p=0.29$). Global descriptors of the half fail: area-share 10.6\% and D2 0.0\% at 5,000 parts, because the half's area mix and distances are not the whole part's.

\begin{table}[t]
\caption{Half a part cut through its faces, Zero-to-CAD, 293 queries, in the nested scale libraries of Table~\ref{tab:data}: right part in the top five (ranked first).}
\label{tab:halves}
\centering\small
\begin{tabular}{lcccc}
\toprule
Method & 430 parts & 2,000 & 5,000 & 19,995\\
\midrule
Pieces vote & 53.2 (31.7) & 34.8 (21.5) & 24.9 (14.7) & 14.3 (9.6)\\
Vote, then re-rank the top 50 & 65.2 (44.4) & 44.0 (30.7) & 35.2 (24.6) & 21.5 (16.7)\\
Size fact + vote & 96.9 (77.1) & 84.6 (63.5) & 76.1 (47.8) & 58.0 (41.0)\\
Size fact + vote + re-rank & 99.0 (82.9) & 91.1 (69.3) & \textbf{84.0 (62.8)} & \textbf{66.2 (46.1)}\\
\quad same, cut face removed & 99.0 (86.3) & 92.1 (75.9) & 87.3 (69.8) & 76.6 (57.7)\\
Size fact alone (ranked by size error) & -- & -- & 29.7 & 11.9\\
\midrule
Whole-part vector of the half & 66.9 & 39.9 & 25.3 & 11.3\\
Area-share & 29.4 & 16.0 & 10.6 & 3.1\\
D2 & 2.7 & 0.3 & 0.0 & 0.0\\
UV-Net-style encoder, trained & 51.9 (30.0) & 33.4 (20.1) & 27.3 (16.0) & 17.4 (10.6)\\
DGCNN, trained & 45.7 (19.1) & 23.5 (8.5) & 13.3 (6.5) & 6.5 (2.7)\\
OpenShape, pretrained & -- & -- & 14.7 & 11.3\\
Size fact + OpenShape & -- & -- & 70.3 & 45.1\\
\bottomrule
\end{tabular}
\end{table}

\emph{Facts first.} A rough size of the whole part admits only parts within 15\%; the vote and re-rank then order them. This puts 84.0\% of halves in the top five at 5,000 parts and 66.2\% at 19,995. Size alone, sorting the admitted parts by size error, finds 11.9\% at 19,995, so within the filter the pieces do the ranking (Table~\ref{tab:halves}). Given the same size fact, OpenShape reaches 45.1\%, below size with the vote alone (58.0\%; 40 queries against 78, $p<10^{-3}$). Removing the flat cut face, which no library part has and which a user can do when they chose the section plane, adds 3 points at 5,000 parts and 10 at 19,995.

\emph{Scale.} Table~\ref{tab:scale100k} extends the test to the whole Zero-to-CAD release. The size fact keeps the true part, but the number of parts passing it grows in proportion to the library, from a median of 62.5 at 5,000 parts to 1,330 at 99,957, so one fact narrows less as the library grows, and the top five falls to 45.7\% (57.4\% without the cut face).

\begin{table}[t]
\caption{Half a part cut through its faces as the Zero-to-CAD library grows: top five (ranked first).}
\label{tab:scale100k}
\centering\small
\begin{tabular}{lcccc}
\toprule
Method & 5,000 & 19,995 & 50,000 & 99,957\\
\midrule
Pieces vote & 24.9 & 14.3 & 11.9 & 7.5\\
Size fact + vote + re-rank & 84.0 (62.8) & 66.2 (46.1) & 56.3 (39.9) & 45.7 (32.8)\\
\quad same, cut face removed & 87.3 (69.8) & 76.6 (57.7) & 67.0 (49.8) & 57.4 (43.3)\\
\bottomrule
\end{tabular}
\end{table}

\begin{figure}[t]
\centering
\includegraphics[width=0.96\textwidth]{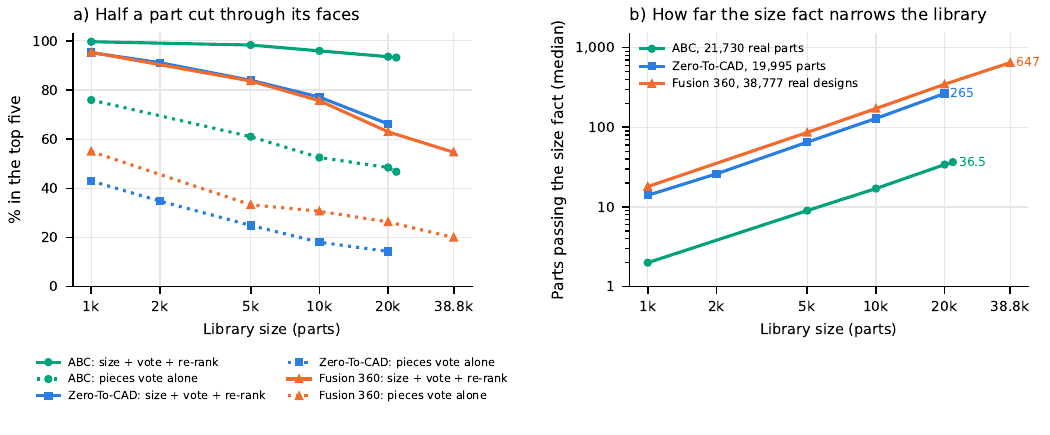}
\caption{Half parts on three libraries tested the same way. (a) Right part in the top five: size fact + vote + re-rank (solid) and the pieces vote alone (dotted). (b) Median number of library parts that pass the size fact (three sides, up to 10\% error, 15\% tolerance).}
\label{fig:real}
\end{figure}

\emph{Real parts.} Fig.~\ref{fig:real} repeats the test on ABC and Fusion~360 parts with the same protocol. ABC sizes, in real units, spread so widely that the size fact leaves a median of 34 of 20,000 parts (Zero-to-CAD 265 of 19,995, Fusion~360 346 of 20,000), rising to 36.5 among all 21,730 ABC parts and 647 among all 38,777 Fusion~360 designs (the values labelled in Fig.~\ref{fig:real}b); size with re-rank then finds 93.2\% of halves in the top five among 21,730 ABC parts, where the pieces vote alone finds 46.8\% (137 queries against 0, $p<10^{-40}$), and 95.6\% without the cut face. Fusion~360 designs, whose size fact holds proportions only, behave like Zero-to-CAD parts: 63.0\% at 20,000 parts and 54.7\% among all 38,777, and dropping the cut face helps clearly there (70.3\% among 38,777; 55 queries against 8, $p<10^{-9}$). The pieces alone are also stronger on real parts (48.5\% at 20,000 ABC parts and 26.3\% at 20,000 Fusion~360 parts, against 14.3\% at 19,995 Zero-to-CAD parts), because real parts differ more from one another.

\emph{Smaller fragments.} Table~\ref{tab:frag} shows where the vote's reach ends. A quarter or a tenth of a part, or a box around a point or a hole, carries too few pieces: the vote alone finds under 4\% of them among 19,995 parts and under 7\% among 5,000. The size fact still helps (21.8\% of tenths at 19,995 parts), but a fragment-aware size is needed before such queries become useful.

\begin{table}[t]
\caption{Fragments smaller than a half, Zero-to-CAD: top five at 19,995 parts (5,000 in brackets).}
\label{tab:frag}
\centering\small
\begin{tabular}{lcc}
\toprule
Fragment & Pieces vote alone & Size fact + vote\\
\midrule
Half (50\% of the area) & 14.3\% (24.9\%) & 58.0\% (76.1\%)\\
Quarter (25\%) & 3.8\% (6.8\%) & 28.8\% (53.8\%)\\
Tenth (10\%) & 0.7\% (1.4\%) & 21.8\% (39.9\%)\\
Box around a surface point (206 queries) & 0.5\% (1.9\%) & 17.0\% (29.6\%)\\
Box around the largest hole (148 queries) & 1.4\% (3.4\%) & 12.2\% (25.7\%)\\
\bottomrule
\end{tabular}
\end{table}

\subsection{File exchange}\label{sec:exchange}
CAD files travel between systems. Among 19,995 Zero-to-CAD parts (Table~\ref{tab:exchange}), an IGES round trip keeps exact matching (99.0\% of whole parts found first by the vote). Converting every face to a B-spline removes the analytic surfaces that pieces are built on, and every exact method falls to 0.3\%; recognising analytic surfaces again on entry restores 96.7\%. D2 survives the conversion better (88.3\%) because it samples the surface and ignores how it is described. The design consequence is to run surface recognition on entry for files whose faces arrive as B-splines.

\begin{table}[t]
\caption{File exchange: whole part found first among 19,995 Zero-to-CAD parts.}
\label{tab:exchange}
\centering\small
\begin{tabular}{lccc}
\toprule
Method & IGES round trip & All faces as B-splines & B-splines, then recognition\\
\midrule
Face-count & 85.0\% & 0.3\% & 81.3\%\\
Area-share & 95.7\% & 0.3\% & 91.7\%\\
D2 & 95.0\% & 88.3\% & 83.0\%\\
Pieces, one-step & 96.0\% & 0.3\% & 94.0\%\\
Pieces vote & \textbf{99.0\%} & 0.3\% & \textbf{96.7\%}\\
Area, volume unchanged (0.1\%) & 95\% of parts & 67\% & 74\%\\
\bottomrule
\end{tabular}
\end{table}

\subsection{Mirror images}\label{sec:mirror}
For all 293 query parts, the fingerprint of the mirror image equals the part's own, so the vote returns the original first for every mirror query. Most generated parts are symmetric: 278 of them (95\%) match their own reflection within sampling noise. For the 15 parts with a distinct mirror image, which a catalogue would list as separate left- and right-hand part numbers, one stored number, the sign of the determinant of the part's own axes each oriented by the skewness of the surface along it, differs between part and mirror for all 15 and is decisive for 14. Storing it lets a system report ``mirror image of'' instead of an exact match; it is not part of the ranking.

\subsection{Search settings}\label{sec:settings}
Using 20 to 80 nearest pieces in the vote (default 40), or shortlists of 20 to 200 parts (default 50), moves results by a few points. The descriptor's own constants were not varied.

\subsection{Speed and storage}\label{sec:speed}
Through PostgreSQL with pgvector (743 parts, 17,223 pieces), a part costs 12.3\,KB including indexes; median latency is 1.7\,ms for a whole-part search, 11.9\,ms with re-ranking and 9.0\,ms for a pieces vote, and the HNSW index matches exact search (recall@10 = 1.0). At 19,995 parts an HNSW index (M = 16, ef\_search = 100) answers a whole-part search in 0.143\,ms against 2.29\,ms for an exact scan, at recall@10 0.999, with 3.3\,KB of vectors and 8.7\,KB of index per part. On ABC parts, which carry more pieces, a part search takes 0.109\,ms and the nearest-piece search of a vote 1.0\,ms; fingerprinting takes 0.35\,s per part (median; 95th percentile 7.2\,s). Storing the vectors as 16-bit floats returns the same ten nearest parts for 99.6\% and the same forty nearest pieces for 99.7\% of 1,000 random queries, at about half the storage. Filters such as the size fact are applied by an exact scan of the rows that pass them; the companion paper on the retrieval layer reports why an approximate index is unsafe under selective filters~\cite{pg3}.

\section{Discussion}\label{sec:discussion}
\textbf{Invariance by construction.} Re-cutting faces and rotating a part change its file but not its geometry, so a representation built from exact surfaces in the part's own axes cannot tell the copies apart, at any library size. The measurements agree: rotated and split-and-rotated copies are found first in 100\% of cases among 99,957 generated parts and 38,777 Fusion~360 designs, and in 571 of 572 among 21,730 ABC parts, where the one miss ranks second; the other re-cuts were tested on 423 parts. Descriptors that see a tessellation (D2), a set of sampled points (DGCNN, OpenShape) or sampled face grids (the UV-Net-style encoder) must either be insensitive to how the surface is cut and turned or learn to be. FoV-Net~\cite{ballegeer2026fovnet} shows that careful input design can make a learned B-rep network robust to rotation; our trained baselines, given rotation and cut augmentation, still lost first place on a fifth of copies at 20,000 parts. For the narrow task of finding the same part, invariance that holds by construction is both stronger and cheaper.

\textbf{What pieces add.} Invariance alone does not justify pieces: the area-share baseline is also invariant once files are repaired. Pieces outperform the simpler descriptors on similar parts (98.6\% against 83.2\%), where directions and neighbours separate families, and they are the unit through which a fragment can vote.

\textbf{Why half parts stay hard.} A cut through the faces leaves a new face that no library part has, removes features, and shares the remaining pieces with ever more look-alikes as the library grows. No single signal escapes this: the vote, trained encoders, a pretrained foundation model and global descriptors all fall with library size. What works is to let a CAD fact narrow the library first and to rank within it by geometry. How far that carries depends on how much the fact narrows: real ABC parts, whose sizes spread widely, keep 93\% among 21,730 parts, while Zero-to-CAD parts and Fusion~360 proportions keep about two thirds at 20,000. The size fact's tolerance must also cover its error, or the true part is filtered out. Fusing pieces with pictures, reported in the companion paper on the retrieval layer~\cite{pg3}, raises the half-part results further, because pieces and pictures fail on different halves.

\section{Limitations}\label{sec:limits}
Zero-to-CAD parts are generated by one program; the ABC and Fusion~360 results show that the findings carry over to real parts from two other CAD systems, but no company library was tested. Re-cut copies were written with OpenCASCADE's cutter rather than re-exported by other CAD systems. Files with several solids were skipped (32.3\% of the ABC files, 8.3\% of Fusion~360), so assemblies and multi-body parts are outside these tests. A part and its mirror image share a fingerprint, and piece positions are not stored. Half parts were cut through one median plane per part, and the size fact was simulated with a fixed error. The trained baselines had a budget of two GPU hours each, and FoV-Net was not run. Fragments smaller than a half are not solved. Mesh files (STL, OBJ) have no B-rep and no pieces; the companion paper covers them through pictures~\cite{pg2}.

\section{Conclusion}
When a part's exact B-rep is available, pieces in the part's own axes find re-cut and rotated copies of it: rotated and split-and-rotated copies are found first in 100\% of cases among 99,957 generated parts and 38,777 real Fusion~360 designs, and in 571 of 572 among 21,730 real ABC parts, at 0.14\,ms per query and about 12\,KB per part, where trained and pretrained descriptors lose first place on up to a fifth of copies. Files whose faces arrive as B-splines need surface recognition first. Pieces rank similar parts better than simpler descriptors (98.6\% against 83.2\%). For half a part cut through its faces they are one useful signal rather than a solution: weak alone, they find 84\% of halves among 5,000 parts and 93\% among real ABC parts once a CAD size fact narrows the library. In practice, a part search system should compute its descriptors from the exact surfaces, use facts known about the part, such as its size, to reduce the library first, and then rank the remaining parts by geometric similarity.

\section*{Data Description}
Real data: ABC (\url{https://deep-geometry.github.io/abc-dataset}) and the Fusion~360 Gallery segmentation set (\url{https://github.com/AutodeskAILab/Fusion360GalleryDataset}; non-commercial research licence). Public generated data: Zero-To-CAD-100k (\url{https://huggingface.co/datasets/ADSKAILab/Zero-To-CAD-100k}). Generated for this work with fixed seeds and not published online: the 320 family parts and near variants, the altered and cut queries, the fragments, the exchanged files and the simulated size facts.

\section*{Use of AI Tools}
An AI assistant (Claude, Anthropic) was used to write analysis code and notebooks, to draft and edit text, to check reported numbers against the stored results, and to check references against arXiv, Crossref and publishers' pages. The authors reviewed the code, the results and the text, and take responsibility for the paper.

\bibliographystyle{IEEEtran}
\bibliography{refs}

\appendix
\section{Experiments and Stored Runs}\label{app:runs}
Each result traces to a stored run with its code, inputs, seeds and outputs; Table~\ref{tab:runs} maps the sections to the run identifiers used in our records. The identifiers are shared by the three companion papers: one run can hold several experiments, so the same identifier can appear in more than one paper.

\begin{table}[h]
\caption{Sections and the stored runs behind them.}
\label{tab:runs}
\centering\small
\begin{tabular}{p{11.2cm}l}
\toprule
Result & Runs\\
\midrule
Altered copies, similar parts, database speed (Tables~\ref{tab:copies}, \ref{tab:similar}) & Geometry test, 6 Oct 2026\\
Copies and halves at 430 to 19,995 parts; HNSW speed (Table~\ref{tab:scale}) & R008\\
Half parts cut through their faces (Table~\ref{tab:halves}) & R010d\\
Half parts on three libraries (Fig.~\ref{fig:real}) & R018, R019, R022\\
File exchange (Table~\ref{tab:exchange}) & R010c\\
Trained DGCNN; trained UV-Net-style encoder & R012; R016b\\
Zero-to-CAD-100k (Tables~\ref{tab:scale}, \ref{tab:scale100k}) & R014\\
ABC, one chunk; ABC, four chunks & R009b; R018\\
Fusion 360 Gallery & R019\\
16-bit vectors & R020\\
Size fact alone, fragments, mirror images, search settings & R023\\
OpenShape and the Light Field Descriptor & R025; R026 (Fusion 360)\\
\bottomrule
\end{tabular}
\end{table}

\end{document}